\documentclass{article}

\usepackage{PRIMEarxiv}

\usepackage[utf8]{inputenc} 
\usepackage[T1]{fontenc}    
\usepackage{hyperref}       
\usepackage{url}            
\usepackage{booktabs}       
\usepackage{amsfonts}       
\usepackage{nicefrac}       
\usepackage{microtype}      
\usepackage{fancyhdr}       
\usepackage{graphicx}       
\usepackage{xcolor}         
\usepackage[section]{placeins} 
\usepackage{needspace}
\graphicspath{{media/}}     

\newcommand{\todo}[1]{\textcolor{red}{[#1]}}

\title{ThinkVoice-Santral: A Turkish Call Center ASR Evaluation Set}

\author{
  Bilal Emir Uçar \quad Mert Sefa Yavuz\quad Nur Hazal Çufalcı \\
  \textbf{Büşra Hadimlioğlu \quad Yavuz Kömeçoğlu} \\[4pt]
  ThinkVoice \qquad \\[2pt]
  {\small\texttt{\{bilalemir.ucar, hazal.cufalci, busra.hadimlioglu, yavuz.komecoglu\}@kodiks.com}} \\
}
\begin{document}
\maketitle

\begin{abstract}
As voice agents and call center analytics become widespread, it is increasingly important to assess how automatic speech recognition (ASR) systems perform on customer calls. Widely used benchmarks are of limited value for this purpose: a system that achieves a low error rate on clean recordings may perform considerably worse on telephone calls, which are noisy and spontaneous. For Turkish, this gap is difficult to measure, as open conversational telephone data is scarce. We introduce \textbf{ThinkVoice-Santral}, an evaluation set for Turkish call center speech recognition. It comprises 2.45 hours of manually verified customer speech in 1,759 segments from 104 role-played calls to voice agents over a telephone line, made by 10 speakers and covering eight customer service scenarios in four domains. The calls were recorded under a standard and a challenging condition, the latter including colloquial speech, background noise, spelling and e-mail dictation, and each segment is tagged according to whether it contains a number, a spelled word or an e-mail address. An evaluation of seven commercial ASR systems and Whisper large-v3 shows that error rates are 2.7 to 4.6 times higher in the challenging condition and that the most accurate system differs between the two conditions. The dataset and the evaluation code are publicly available at \url{https://huggingface.co/datasets/ThinkVoiceAI/ThinkVoice-Santral}.
\end{abstract}


\section{Introduction}

Automatic speech recognition (ASR) has become a core component of AI-assisted customer service operations. In call analytics, transcripts of recorded conversations serve as input to processes such as quality monitoring, agent evaluation and topic detection. In voice agents, the transcript of each caller turn is passed to a language model that determines the next action. A transcription error at this stage therefore causes the system to act on incorrect information~\cite{mubench}.

The growing use of these systems makes it increasingly important to evaluate them on data that is representative of call center speech. ASR systems are commonly evaluated on datasets such as FLEURS~\cite{fleurs} and Common Voice~\cite{commonvoice}, which consist of read speech recorded under considerably cleaner conditions than telephone speech. Systems may achieve low error rates on these datasets, whereas in customer calls the audio is transmitted over a telephone channel, callers frequently speak from noisy environments, and a substantial part of the content consists of numbers, names and addresses. Results obtained on such datasets are therefore not indicative of performance in customer calls.

For Turkish, open data on which this performance can be measured remains limited. Openly available Turkish datasets such as FLEURS differ substantially from telephone speech. To our knowledge, the only open evaluation set that contains Turkish customer calls is mu-bench~\cite{mubench}, which includes approximately one hour of Turkish speech from a single banking scenario. To address this gap, we introduce \textbf{ThinkVoice-Santral}, an evaluation set for Turkish call center speech recognition. It comprises 2.45 hours of customer speech from 104 role-played calls to voice agents over a telephone line, covering eight scenarios in four domains. The calls were recorded under standard and challenging conditions, with the challenging calls made in the banking domain. Each segment is tagged according to whether it contains a number, a spelled word or an e-mail address.

\needspace{9\baselineskip}
Our contributions are as follows:
\begin{itemize}
    \item We release \textbf{ThinkVoice-Santral}, a multi-domain Turkish call center ASR evaluation set with manually verified transcripts, standard and challenging recording conditions, and content tags for numbers, spelling and e-mail addresses.
    \item We evaluate seven commercial ASR systems and Whisper large-v3 on this dataset and release the normalization and evaluation code, so that the results can be reproduced and extended to other systems.
    \item We show that a single overall error rate hides where ASR systems fail in customer calls: error rates are 2.7 to 4.6 times higher in the challenging condition, the ranking of systems changes between conditions, and the largest differences are observed in spelling and e-mail dictation.
\end{itemize}

\section{Related Work}

Recent work on Turkish ASR has followed the shift from hybrid systems to end-to-end models. Deep neural acoustic models combined with neural language models improved accuracy over earlier systems~\cite{Gormez2024}, self-supervised models such as wav2vec 2.0 and HuBERT have been fine-tuned for Turkish~\cite{Tasar2024,Safaya2022}, and since the release of Whisper~\cite{whisper} many studies have evaluated and fine-tuned large multilingual models~\cite{Mercan2023,Polat2024}. These models are mostly trained and evaluated on Common Voice~\cite{commonvoice} and FLEURS~\cite{fleurs}, together with corpora such as TSC~\cite{tsc} and MediaSpeech~\cite{mediaspeech}, which consist of read or broadcast speech. Studies that compare Turkish ASR systems directly~\cite{Kamali2025,Oyucu2022} likewise rely on relatively clean recordings. Reported error rates for Turkish therefore mainly reflect performance on prepared speech.

The gap between such speech and conversational speech is well documented. Telephone corpora such as Switchboard~\cite{switchboard} have long been used to study conversational ASR in English, and Maheshwari et al.~\cite{maheshwari2024} show that current models perform considerably worse on unscripted phone conversations than on standard benchmarks. Closest to our work, mu-bench~\cite{mubench} evaluates commercial ASR providers on calls between human callers and an AI banking agent in five languages, including Turkish. Its Turkish portion contains about one hour of speech from a single banking scenario. For Turkish specifically, the COSMOS Speech Benchmark~\cite{cosmosbench} ranks ASR systems on recordings of real telephone calls, but these recordings are not publicly available. Our dataset follows a collection setup similar to that of mu-bench, but covers eight scenarios in four domains with 2.45 hours of Turkish speech, distinguishes standard and challenging recording conditions, and is released openly so that other systems can be evaluated on the same data.

\section{Dataset}

\subsection{Data Collection}

The dataset consists of telephone calls between human callers and voice agents. We designed eight customer service scenarios in four domains (Section~\ref{sec:scenarios}) and built a separate AI voice agent for each scenario, representing the customer service line of a fictional company. The agents ran on our voice agent platform, and participants called them from their own phones through a telephone switchboard, so that the recordings have the characteristics of a real telephone line. Customer and agent speech were recorded on separate channels; since the agent speech is synthetic, only the customer channel is included in the dataset. The audio is provided as 8~kHz mono, the sampling rate of the telephone channel.

Before each call, participants were given a role card describing a fictional customer. The card contained an identity (name, customer or policy number and, depending on the scenario, address, order or account details), the situation that led to the call, and the questions the participant was expected to ask. Participants were asked to speak in their own words and to describe the situation as if they had experienced it themselves, while giving identifiers such as order numbers and addresses exactly as written on the card. An example role card is provided in Appendix~\ref{app:rolecard}. Ten native speakers of Turkish took part in the data collection, and all names, numbers and addresses used in the calls are fictional. Each customer turn forms one segment. Draft transcripts were produced by our in-house ASR model, which is not one of the evaluated systems. A human annotator then listened to every segment and corrected the transcript wherever it did not match the audio.

\subsection{Scenarios}
\label{sec:scenarios}

The dataset covers eight customer service scenarios in four domains: banking, e-commerce and logistics, telecommunications, and insurance (Table~\ref{tab:scenarios}).
\needspace{8\baselineskip}

\begin{table}[!htbp]
\centering
\small
\caption{Scenarios included in the dataset.}
\label{tab:scenarios}
\begin{tabular}{lll}
\toprule
Domain & Scenario & Customer goal \\
\midrule
Banking & Lost or stolen card & Block the card and request a new one \\
Banking & Transaction dispute & Dispute an unrecognized transaction \\
Banking & Account information update & Change e-mail, phone number or address \\
E-commerce \& logistics & Order tracking & Learn the status of a delayed order \\
E-commerce \& logistics & Return and exchange & Return a product or exchange its size \\
Telecommunications & Bill dispute and tariff change & Dispute a high bill and change the tariff \\
Insurance & Vehicle accident report & Report an accident and open a damage claim \\
Insurance & Health insurance pre-authorization & Get approval for a procedure or a refund \\
\bottomrule
\end{tabular}
\end{table}

The calls were recorded under two conditions. In the \textit{standard} condition, participants received no instructions beyond the role card. In the \textit{challenging} condition, they were asked to speak in a more colloquial style and to call from a noisy environment, and the voice agents asked them for details that are difficult to convey over the phone, such as spelling a name letter by letter or dictating an e-mail address. Such situations are common in customer calls but rare in existing Turkish speech datasets. In addition, each segment carries three content tags, derived from the reference transcripts with rule-based matching, which indicate whether it contains a spoken number, a spelled word or an e-mail address; a segment may carry more than one tag.

\subsection{Statistics}

The dataset contains 1,759 segments from 104 calls, amounting to 147.2 minutes (2.45 hours) of customer speech and 21,392 words. Table~\ref{tab:stats} gives the distribution over scenarios. Banking is the largest domain with three scenarios and 65.8 minutes of speech, while the other five scenarios contribute between 11.5 and 24.9 minutes each. The average segment duration is 5.02 seconds and the median is 3.33 seconds.

\begin{table}[!htbp]
\centering
\small
\setlength{\tabcolsep}{4pt}
\caption{Dataset statistics by scenario. All values refer to customer speech.}
\label{tab:stats}
\begin{tabular}{llrrrrr}
\toprule
Domain & Scenario & Calls & Segments & Minutes & Avg. seg. (s) & Words \\
\midrule
Banking & Lost or stolen card & 16 & 229 & 22.3 & 5.84 & 3,274 \\
Banking & Transaction dispute & 8 & 184 & 12.3 & 4.00 & 1,718 \\
Banking & Account information update & 16 & 332 & 31.2 & 5.65 & 4,371 \\
E-commerce \& logistics & Order tracking & 10 & 154 & 12.3 & 4.78 & 1,868 \\
E-commerce \& logistics & Return and exchange & 8 & 159 & 11.8 & 4.45 & 1,741 \\
Telecommunications & Bill dispute and tariff change & 28 & 318 & 24.9 & 4.69 & 3,803 \\
Insurance & Vehicle accident report & 10 & 259 & 21.0 & 4.87 & 3,012 \\
Insurance & Health insurance pre-authorization & 8 & 124 & 11.5 & 5.55 & 1,605 \\
\midrule
Total & & 104 & 1,759 & 147.2 & 5.02 & 21,392 \\
\bottomrule
\end{tabular}
\end{table}

Table~\ref{tab:conditions} shows the split between the two conditions. The challenging condition accounts for 26.8\% of the total duration. It covers all calls of the account information update scenario and part of the lost or stolen card scenario (68 of its 229 segments); the remaining six scenarios were recorded in the standard condition only. Spoken numbers are frequent in both conditions, whereas spelling and e-mail dictation occur almost exclusively in the challenging condition.

\begin{table}[!htbp]
\centering
\caption{Calls, segments and content tags by condition. A segment can carry more than one tag.}
\label{tab:conditions}
\begin{tabular}{lrrrrrr}
\toprule
Condition & Calls & Segments & Minutes & Number & Spelling & E-mail \\
\midrule
Standard & 79 & 1,359 & 107.8 & 360 & 7 & 0 \\
Challenging & 25 & 400 & 39.4 & 124 & 49 & 38 \\
\midrule
Total & 104 & 1,759 & 147.2 & 484 & 56 & 38 \\
\bottomrule
\end{tabular}
\end{table}

The dataset is released on Hugging Face.\footnote{\todo{https://huggingface.co/datasets/ThinkVoiceAI/ThinkVoice-Santral}} Each segment is provided as a separate audio file together with its reference transcript, segment and call identifiers, domain, scenario, condition, the three content tags, its start and end times within the call, its duration, and its number of words.

\subsection{Comparison with Existing Datasets}

Table~\ref{tab:comparison} compares our dataset with openly available datasets that contain Turkish speech. The larger Turkish resources consist of read speech or of speech collected from broadcast and online media, and none of them contains telephone conversations. The only open dataset with Turkish customer calls that we are aware of is mu-bench~\cite{mubench}, whose Turkish portion contains about one hour of speech from a single banking scenario. To our knowledge, ThinkVoice-Santral is the only openly available Turkish dataset that combines conversational telephone speech with multiple customer service domains.

\begin{table}[!htbp]
\centering
\caption{Comparison with openly available datasets containing Turkish speech.}
\label{tab:comparison}
\begin{tabular}{llccr}
\toprule
Dataset & Speech type & Telephone & Scenarios & Turkish (h) \\
\midrule
FLEURS~\cite{fleurs} & Read & No & -- & $\approx$12 \\
TSC~\cite{tsc} & Broadcast and media & No & -- & 218.2 \\
MediaSpeech~\cite{mediaspeech} & Broadcast and media & No & -- & 10 \\
mu-bench (tr-TR)~\cite{mubench} & Conversational & Yes & 1 & 1.18 \\
\textbf{ThinkVoice-Santral} & Conversational & Yes & 8 & 2.45 \\
\bottomrule
\end{tabular}
\end{table}

\section{Evaluation}

We evaluate eight ASR systems. Seven are commercial speech-to-text services: Soniox (stt-async-v6), Deepgram (nova-3), Google (gemini-transcribe-1), ElevenLabs (scribe\_v3), OpenAI (gpt-transcribe), AssemblyAI (assemblyai-stt-3-7) and Speechmatics (enhanced). The eighth is Whisper large-v3~\cite{whisper}, which we include as a widely used open-source baseline. All systems receive the same input: each segment is transcribed separately, the language is fixed to Turkish, and automatic language detection is turned off where a provider offers it. No custom vocabulary, prompt or other provider-specific adaptation is used.

\subsection{Text Normalization}

ASR systems differ in how they write what they recognize. One system writes a phone number in digits and another in words; one writes an e-mail address with symbols and another as it is spoken. Compared directly with the reference transcripts, such differences would be counted as errors even though the system recognized the speech correctly. We therefore normalize the reference and the system output before scoring, with the aim of not penalizing a system for a correct output written in a different format. The principle is that a difference counts as an error only if it changes what was said: a wrong word, a wrong digit, or a missing or extra suffix is still an error.

The normalization covers casing, punctuation, hesitation sounds, numbers, spelled letters, e-mail addresses and colloquial spellings, and is applied identically to the reference and the system output. Numbers are converted to digits and compared digit by digit, so each digit counts as one token. Table~\ref{tab:normalization} gives examples, and the full set of rules is available in the released code.\footnote{\todo{https://github.com/ThinkVoiceAI/ThinkVoice-Santral}}

\begin{table}[!htbp]
\centering
\small
\caption{Examples of reference and system output pairs and the number of errors counted after normalization.}
\label{tab:normalization}
\begin{tabular}{llc}
\toprule
Reference & System output & Errors \\
\midrule
Yüzde otuz beş indirim var. & \%35 indirim var & 0 \\
Saat on kırkta çıkıyorum. & Saat 10.40'ta çıkıyorum & 0 \\
Seksen dört R F E üç yüz on yedi. & 84 RFE 317 & 0 \\
Tuncay alt tire bozdağ seksen dört et gmail nokta com. & tuncay\_bozdag84@gmail.com & 0 \\
B O Z D A Ğ. & Be o ze de a yumuşak ge. & 0 \\
ThinkVoice bankı aradım & think voice bankı aradım & 0 \\
soyadım yanlış yazılıyo & soyadım yanlış yazılıyor & 0 \\
\midrule
Yetmiş sekiz otuz dört altmış bir sıfır iki. & 78346502 & 1 \\
Yarın sabah geleceğim. & Yarın geleceğim. & 1 \\
kitabı aldım & kitap aldım & 1 \\
\bottomrule
\end{tabular}
\end{table}
\needspace{8\baselineskip}

\subsection{Metrics}

We report word error rate (WER) as the main metric and character error rate (CER) alongside it. Both are computed at the corpus level, as the total number of errors divided by the total number of reference tokens. All 1,759 segments are scored for every system, including those for which a system returned no text.

Since every segment carries its domain, condition and content tags, results are reported not only overall but also separately for the standard and challenging conditions, for each of the four domains, and for segments that contain numbers, spelling or e-mail addresses.

\section{Results}

\subsection{Overall Results}

Table~\ref{tab:overall} shows the results for all systems on the full dataset and separately for the two conditions. Overall WER ranges from 9.44\% to 15.42\% for the commercial systems, and Whisper large-v3 has the highest error rate at 18.89\%. CER follows the same general pattern.

\begin{table}[!htbp]
\centering
\caption{WER and CER (\%) on the full dataset, and WER by condition. The best value in each column is shown in bold.}
\label{tab:overall}
\begin{tabular}{llrrrr}
\toprule
 & & \multicolumn{2}{c}{All segments} & \multicolumn{2}{c}{WER by condition} \\
\cmidrule(lr){3-4} \cmidrule(lr){5-6}
Provider & Model & WER & CER & Standard & Challenging \\
\midrule
Soniox & stt-async-v6 & \textbf{9.44} & \textbf{4.80} & 6.43 & \textbf{17.81} \\
Deepgram & nova-3 & 10.77 & 6.05 & \textbf{5.51} & 25.39 \\
Google & gemini-transcribe-1 & 11.91 & 7.55 & 6.88 & 25.90 \\
ElevenLabs & scribe\_v3 & 12.35 & 6.77 & 7.47 & 25.94 \\
OpenAI & gpt-transcribe & 13.73 & 7.91 & 8.10 & 29.37 \\
AssemblyAI & assemblyai-stt-3-7 & 14.39 & 7.05 & 9.54 & 27.88 \\
Speechmatics & enhanced & 15.42 & 8.98 & 10.68 & 28.60 \\
OpenAI (open source) & whisper-large-v3 & 18.89 & 10.95 & 12.20 & 37.48 \\
\bottomrule
\end{tabular}
\end{table}

The overall score hides a large gap between the two conditions. For every system, the error rate is several times higher in the challenging condition, and the ranking changes as well: the system that is most accurate on standard speech is not the most accurate on challenging speech. This difference has practical consequences. The challenging condition covers exactly the moments on which the outcome of a customer call depends, such as confirming a name, verifying a phone number or taking down an e-mail address, and an error there costs far more than an error elsewhere in the conversation. A system intended for customer calls should therefore be judged by how it handles these moments, not by its overall error rate alone.

\subsection{Results by Domain and Content}

Table~\ref{tab:domain} gives the WER for each domain. Banking has by far the highest error rates, roughly twice those of the other domains, but this should not be read as banking being inherently harder to transcribe. It is the domain in which the challenging calls were recorded, and the other domains would be expected to move closer to it if their calls also involved e-mail dictation, spelling or background noise. Domain and condition are therefore two separate sources of difficulty. The effect of the domain itself is visible among the three domains recorded in the standard condition only: insurance is harder than e-commerce and telecommunications for every system, which shows that the content of a call affects recognition even when the recording conditions are the same.

\begin{table}[!htbp]
\centering
\small
\setlength{\tabcolsep}{3pt}
\caption{WER (\%) by domain. The best value in each row is shown in bold. Whisper refers to whisper-large-v3.}
\label{tab:domain}
\begin{tabular}{lrrrrrrrr}
\toprule
Domain & Soniox & Deepgram & Google & ElevenLabs & OpenAI & AssemblyAI & Speechmatics & Whisper \\
\midrule
Banking & \textbf{13.15} & 17.47 & 18.27 & 18.34 & 20.75 & 20.47 & 21.39 & 27.13 \\
E-commerce \& logistics & 5.27 & \textbf{5.02} & 5.94 & 7.06 & 6.89 & 7.99 & 8.86 & 10.82 \\
Telecommunications & 6.34 & \textbf{4.67} & 6.16 & 5.81 & 8.47 & 7.78 & 10.02 & 10.67 \\
Insurance & 7.73 & \textbf{6.70} & 8.41 & 9.77 & 9.18 & 12.53 & 12.89 & 15.28 \\
\bottomrule
\end{tabular}
\end{table}

Table~\ref{tab:tags} breaks the results down by content tag within each condition. Spoken numbers are not the main source of errors: in the standard condition, segments that contain a number have a lower WER than untagged segments for every system. The challenging condition, in contrast, is difficult even without numbers, spelling or e-mail addresses, which shows that speaking style and background noise account for a large part of the difficulty. The largest differences between systems appear in spelling and e-mail dictation, where the error rate of the best system is about a third to more than half below that of the other systems. These two groups are small, so the exact values should be read with caution, but they concern exactly the information that a customer service system must capture correctly.

\begin{table}[!htbp]
\centering
\small
\setlength{\tabcolsep}{3pt}
\caption{WER (\%) by condition and content tag. A segment can carry more than one tag. The best value in each row is shown in bold.}
\label{tab:tags}
\begin{tabular}{llrrrrrrrr}
\toprule
Condition & Content & Soniox & Deepgram & Google & ElevenLabs & OpenAI & AssemblyAI & Speechmatics & Whisper \\
\midrule
Standard & Number & 4.68 & \textbf{3.49} & 5.22 & 5.03 & 6.13 & 7.19 & 8.57 & 9.62 \\
Standard & Untagged & 7.46 & \textbf{6.70} & 7.86 & 8.92 & 9.26 & 10.93 & 11.93 & 13.73 \\
\midrule
Challenging & Number & \textbf{16.92} & 21.92 & 21.48 & 22.62 & 28.42 & 25.97 & 25.71 & 39.06 \\
Challenging & Spelling & \textbf{15.10} & 34.37 & 27.01 & 23.04 & 25.42 & 30.44 & 36.62 & 34.50 \\
Challenging & E-mail & \textbf{19.69} & 33.16 & 32.12 & 29.50 & 33.38 & 31.04 & 39.19 & 45.60 \\
Challenging & Untagged & \textbf{19.40} & 24.46 & 28.27 & 27.42 & 29.91 & 26.67 & 26.37 & 36.06 \\
\bottomrule
\end{tabular}
\end{table}

\section{Limitations and Future Work}

The main limitation of the dataset is that the calls are role-played. The error rates we obtain are close to those we observe on our private recordings of real customer calls, which we cannot release, and this suggests that the dataset is a reasonable approximation of real call center speech. It does not, however, reproduce it fully. Real customers show a wider range of accents and speaking styles than our ten speakers, they call from a greater variety of environments, and they are often impatient or upset, which affects how they speak. The challenging condition was designed to bring the data closer to such calls, but it covers only part of this variation. In addition, the challenging condition was recorded in the banking domain only, so the effects of domain and condition cannot be fully separated, and the reported results reflect the commercial systems as they were at the time of evaluation.

In future work, we plan to extend the challenging condition to the other domains and to include more open-source models in the comparison. We also plan to evaluate our own model, trained on call center recordings, in order to measure the effect of domain-specific training data.

\section{Conclusion}

We introduced ThinkVoice-Santral, an open evaluation set for Turkish call center speech recognition, covering four domains and recorded under standard and challenging conditions. Our evaluation of seven commercial ASR systems and Whisper large-v3 shows that an overall error rate gives an incomplete picture of how a system performs in customer calls: error rates are several times higher in the challenging condition, the most accurate system differs between the two conditions, and the largest differences appear in spelling and e-mail dictation. We therefore recommend that ASR systems intended for customer service be evaluated separately on such conditions, and we release the dataset and the evaluation code to make this possible for Turkish.

\bibliographystyle{unsrt}
\bibliography{references}

\clearpage
\appendix
\section{Example Role Card}
\label{app:rolecard}

The role cards were written in Turkish. Below is an English translation of one card from the vehicle accident report scenario, in which participants call the claims line of a fictional insurance company. All names, numbers and license plates are fictional.

\medskip
\noindent\textbf{General instructions.} The agent will ask for your policy number and your name. You will give your own license plate and that of the other party, including the letters. Describe the accident in your own words, as if it had really happened to you. The agent will ask many questions about how the accident happened and what was damaged; do not give short answers, describe what happened in detail. If the agent gives you a claim number, write it down and confirm it by repeating it.

\medskip
\noindent\textbf{Card 51: Rear-ended at a red light}

\begin{center}
\begin{tabular}{ll}
\toprule
Name & Barış Aktaş \\
License plate & 84 KLM 482 \\
Policy number & 503172 \\
Vehicle & White Renault Clio, 2021 \\
Insurance & Comprehensive and compulsory traffic insurance \\
\bottomrule
\end{tabular}
\end{center}

\noindent\textbf{Situation.} This morning at around 08:40, while you were waiting at a red light on Atatürk Street in Ataşehir, a car hit you from behind. Nobody was injured. You and the other driver filled in an accident report together. The rear bumper and the trunk lid are dented, but the car runs. You are now at work.

\medskip
\noindent\textbf{Details you can mention.} The light was red and you had been waiting for half a minute. The car behind you was a gray SUV that braked too late. The impact was hard and your neck is a little stiff, but you are fine. You filled in the report with the other driver at the side of the road; he was calm. You took photos of the damage with your phone, and you have your license and registration with you.

\medskip
\noindent\textbf{Other party.} License plate 84 RFE 317, driver Levent Arıkan, insured by Mavi Kanat Sigorta.

\medskip
\noindent\textbf{What you want.} A claim to be opened and the car to be taken to Akın Oto Kaporta. Ask for a replacement car, because you drive to work every day.

\medskip
\noindent\textbf{Questions to ask.} The accident was not my fault; will I lose my no-claims discount? When will I get the replacement car?

\end{document}